\documentclass[final,5p,times,twocolumn,authoryear]{elsarticle}

\usepackage[utf8]{inputenc}
\usepackage[T1]{fontenc}
\usepackage{amsmath,amssymb,booktabs,graphicx}
\usepackage[expansion=false]{microtype}
\usepackage{xurl,hyperref}
\usepackage{orcidlink}
\usepackage{placeins,flafter}

\hypersetup{hidelinks,
  pdftitle={Beyond Weight Reconstruction: Layer-Wise Compression Sensitivity in Large Language Models},
  pdfauthor={Jorge Mart\'inez Mart\'in, Jordi Duch, Alejandro Mata Ali, Miguel Franco Hernando, Sergio Mu\~niz Subi\~nas, Javier Sedano, Kevin Mons\'alvez Pozo}}
\begin{document}

\begin{frontmatter}

\title{Beyond Weight Reconstruction: Layer-Wise Compression Sensitivity in Large Language Models}

\author[inst1]{Jorge Mart\'inez Mart\'in\,\orcidlink{0009-0004-9336-3165}\corref{cor1}}
\ead{jorge.martinez@itcl.es}

\author[inst2,inst3]{Jordi Duch\,\orcidlink{0000-0003-2639-6333}}
\ead{jordi.duch@urv.cat}

\author[inst1]{Alejandro Mata Ali\,\orcidlink{0009-0006-7289-8827}}
\ead{alejandro.mata@itcl.es}

\author[inst1]{Miguel Franco Hernando\,\orcidlink{0009-0009-9059-6832}}
\ead{miguel.franco@itcl.es}

\author[inst1]{Sergio Mu\~niz Subi\~nas\,\orcidlink{0009-0008-7590-0149}}
\ead{sergio.muniz@itcl.es}

\author[inst1]{Javier Sedano\,\orcidlink{0000-0002-4191-8438}}
\ead{javier.sedano@itcl.es}

\author[inst4]{Kevin Mons\'alvez Pozo\,\orcidlink{0000-0002-5695-9187}}
\ead{kevin.monsalvez@uv.es}

\cortext[cor1]{Corresponding author.}

\affiliation[inst1]{
    organization={Instituto Tecnol\'ogico de Castilla y Le\'on},
    city={Burgos},
    country={Spain}
}

\affiliation[inst2]{
    organization={Universitat Rovira i Virgili, Departament d'Enginyeria Inform\`atica i Matem\`atiques},
    city={Tarragona},
    country={Spain}
}

\affiliation[inst3]{
    organization={Universitat Rovira i Virgili, Center for Computational Science and Applied Mathematics (ComSCIAM)},
    city={Tarragona},
    country={Spain}
}

\affiliation[inst4]{
    organization={Image and Signal Processing (ISP) Group, Universitat de Val\`encia},
    city={Valencia},
    country={Spain}
}

\begin{abstract}
Post-training compression via low-rank matrix factorizations and tensor networks offers an efficient way to reduce the memory and inference costs of large language models (LLMs) without retraining. However, standard decompositions minimize unweighted reconstruction error in weight space, overlooking the anisotropic nature of input activation distributions. Through layer-wise sensitivity analyses, we show that functional degradation under compression is highly non-uniform across transformer depth, with specific layers exhibiting extreme fragility. Most notably, compressing the layer-2 MLP of Qwen3-1.7B triggers catastrophic functional collapse even at low compression ratios, an anomaly missed by conventional weight-space diagnostics, yet sharply exposed by activation- and Fisher-weighted error metrics. To address this discrepancy within tensor-network compression, we introduce the Activation-Aware Matrix Product Operator (AMPO), a post-training formulation that rescales input channels using empirical activation statistics prior to sequential TT-SVD truncation and compensates for the scaling at inference time without fine-tuning, alongside a gradient-derived, Fisher-like extension (FWMPO). Through controlled, rank-matched comparisons against matrix factorizations (SVD and ASVD) across Qwen3-1.7B and Qwen3-8B, spanning single-layer sweeps and simultaneous multi-layer compression at 10\% and 20\% global parameter reduction, we demonstrate that AMPO prevents catastrophic collapse in acutely sensitive layers and consistently lowers perplexity over weight-only MPO on WikiText-2 and Penn Treebank. Nevertheless, gains across the broader network remain modest and residual fragility persists in early attention layers, indicating that effective post-training compression requires pairing functional preconditioning with sensitivity-aware rank allocation.

\end{abstract}

\begin{keyword}
Large language models \sep Post-training compression \sep Tensor networks \sep Matrix product operator \sep Activation-Aware decomposition
\end{keyword}

\end{frontmatter}

\section{Introduction}
\label{sec:introduction}

Large language models (LLMs) have achieved remarkable performance across natural language processing tasks, yet their deployment remains constrained by substantial memory requirements and inference costs \citep{zhu2024survey}. Post-training compression offers a way to reduce these demands without full retraining \citep{dettmers2022llmint8, frantar2023sparsegpt}. In particular, low-rank factorizations and tensor networks replace dense weight matrices with low-parameter approximations \citep{wang2025svdllm, xu2023tensorgpt, oseledets2011tensortrain, tomut2024compactifai}. However, standard decompositions typically minimize reconstruction error in weight space, without accounting for the input activation distribution. Consequently, even a small weight residual can produce substantial functional degradation when discarded components align with highly activated input directions \citep{hsu2022fisherweighted, yuan2023asvd, wang2025svdllm}.

In this work, we study this discrepancy between weight-space error and functional degradation through layer-wise sensitivity
analyses. Evaluating single-layer truncated singular value decomposition (TSVD) and Matrix Product Operator (MPO)-based compressions across Llama~3.2-1B-Instruct~\citep{meta2024llama32} and Qwen3-1.7B~\citep{yang2025qwen3} reveals that functional degradation varies dramatically across transformer layers. Most strikingly, we find that compressing the third layer's MLP, corresponding to index~2 in the analysis below, in Qwen3-1.7B induces catastrophic collapse (see Section~\ref{sec:results:layer2}), with projection-level ablations that localize most of this to the down projection weight matrix. Conversely, standard weight-space metrics, such as the singular value spectrum or Frobenius reconstruction error, fail to identify this weight matrix as an outlier. Its pathological behavior only becomes apparent when the approximation error is weighted by empirical input activations or output loss sensitivities (as detailed in Section~\ref{sec:background}).

These results highlight the need to integrate real-world calibration data into the factorized matrix before truncation. While Activation-Aware SVD (ASVD) establishes this principle for low-rank matrix approximations \citep{yuan2023asvd}, recent work extends activation-aware preconditioning to tensor networks \citep{beatini2026awt}. In this context, we study the \emph{Activation-Aware Matrix Product Operator} (AMPO). AMPO rescales projection input channels using empirical activation statistics collected during a calibration pass over a small subset of data, computes the sequential Tensor-Train Singular Value Decomposition (TT-SVD) factorization within this preconditioned space, and subsequently compensates for the scaling during runtime inference. By design, this framework injects functional awareness into tensor networks purely post-training, bypassing the need for gradient-based fine-tuning or end-to-end retraining.

We evaluate activation awareness through strictly matched comparisons within each decomposition family (contrasting SVD with ASVD and MPO with AMPO) across individual layers of Qwen3-1.7B and Qwen3-8B. Functional preservation is monitored through language modeling perplexity (PPL), output Kullback--Leibler divergence (KL) \citep{kullback1951information}, and internal centered kernel alignment (CKA) \citep{kornblith2019similarity}. Our empirical sweep shows that activation awareness can mitigate catastrophic degradation in acutely sensitive layers, as illustrated by the recovery of the Qwen3-1.7B layer-2 MLP. However, across the broader network, typical performance gains remain modest, and residual fragility persists in selected configurations, establishing that input-based scaling alters local geometry without rendering every transformer block uniformly compressible.

The main contributions of this work are as follows:
\begin{itemize}
    \item We identify extreme outliers in layer-wise compression sensitivity that are not apparent from conventional weight-space diagnostics and characterize their behavior using activation- and Fisher-weighted reconstruction errors.
    \item We introduce activation-aware MPO decomposition (AMPO) by embedding activation statistics directly into sequential TT-SVD without post hoc fine-tuning and evaluating its effect on layer-wise sensitivity.
    \item We perform controlled, matched-schedule sweeps across Qwen3-1.7B and Qwen3-8B, showing that activation awareness can prevent catastrophic collapse in sensitive layers while documenting its modest impact across the broader network.
    \item We analyze the severe layer-2 outlier degradation in Qwen3-1.7B, empirically demonstrating how activation-aware methods prevent functional collapse and restore performance.
    \item We formulate and evaluate a secondary gradient-derived Fisher-like channel scaling, showing that it achieves comparable order-of-magnitude effects to activation scaling without providing a systematic advantage.
\end{itemize}
\section{Related Work}
\label{sec:related_work}

\subsection{Low-Rank Factorization for LLM Compression}

Low-rank factorization provides a direct approach to post-training LLM compression by replacing large dense projection matrices with compact matrix factors \citep{wang2025svdllm, yuan2023asvd}. Recent LLM work has moved beyond applying truncated SVD directly to the weights. For example, SVD-LLM uses calibration data to construct a truncation-aware whitening transform and applies a closed-form layer-wise update after truncation \citep{wang2025svdllm}; SVD-LLM V2 further adapts compression allocation and singular-value truncation to estimated truncation loss \citep{wang2025svdllmv2}. More recent approaches also incorporate loss sensitivity into global rank allocation \citep{abbasi2026zerosum}. These methods strengthen the relationship between the low-rank approximation and model behavior, but the compressed operator remains a matrix low-rank factorization.

\subsection{Activation- and Importance-Aware Decomposition}

A related line of research incorporates calibration data directly into the factorization objective. The importance of activation distributions in post-training compression has also been demonstrated in quantization methods such as SmoothQuant and AWQ \citep{xiao2023smoothquant, lin2024awq}. Rather than minimizing unweighted matrix error, Fisher-Weighted SVD (FWSVD) scales parameters by gradient-derived sensitivity \citep{hsu2022fisherweighted}. Similarly, ASVD uses input activation magnitudes to rescale weight matrices before low-rank truncation, addressing variations across channels and layers \citep{yuan2023asvd}, an approach later refined by nested decomposition methods to handle activation shifts \citep{lu2025nsvd}. Beyond independent matrices, LatentLLM combines covariance-based preconditioning with joint high-order tensor factorizations of coupled attention projections \citep{koikeakino2026latentllm}. Distribution-aware tensor decomposition has also been investigated in convolutional neural networks through covariance-weighted reconstruction objectives \citep{kalle2025distribution}. These methods show that calibration data can reshape both matrix and tensor factorizations. In our study, ASVD serves as the standard matrix reference, while gradient-derived Fisher scaling is evaluated as an alternative calibration signal.

\subsection{Tensor-Network and MPO Compression}
Tensor networks offer an alternative parameterization for dense neural operators. In particular, the Tensor-Train (TT) format and its operator equivalent, the MPO, represent high-order tensors as chains of low-rank interconnected cores \citep{oseledets2011tensortrain, novikov2015tensorizing, gao2020mpo}. For language models, tensor factorizations have been applied to compress parameter representations in transformer architectures \citep{xu2023tensorgpt, tomut2024compactifai, kozyrev2026minima}. However, recent evaluations highlight that the structural constraints imposed by tensor decompositions can conflict with the heterogeneous representations learned by modern LLMs \citep{zagitov2026rethinking}, underscoring the need to account for functional importance during compression.

\subsection{Relation to AMPO}

AMPO applies activation-derived diagonal input scaling prior to MPO/TT-SVD, canceling out the scaling within the effective reconstructed operator. Unlike LatentLLM~\citep{koikeakino2026latentllm}, which constructs a joint Tucker/HOSVD representation across coupled attention projections, our approach applies preconditioning before sequential MPO/TT-SVD. Notably, while the present study was in progress, Beatini et al.~\citeyearpar{beatini2026awt} independently introduced Activation-Aware Weight Tensorization (AWT), a closely related method that similarly applies diagonal activation-based preconditioning to TT and TTN decompositions before truncation. To ensure controlled comparisons, matched MPO--AMPO evaluations maintain identical tensorization formats and rank schedules, mirrored by SVD--ASVD at the matrix level. Accordingly, our contribution focuses on the layer-wise characterization of activation-aware MPO/TT-SVD, its comparison with matrix-based factorization, and the evaluation of gradient-derived channel scaling.
\section{Background and Motivation}
\label{sec:background}

\subsection{Weight-Space Approximation and Functional Distortion}
\label{sec:background:distortion}

Consider a linear projection with weight matrix $W \in \mathbb{R}^{d_{\mathrm{out}} \times d_{\mathrm{in}}}$ and a compressed approximation $\widehat{W}$. Defining the reconstruction residual as $\Delta W = W - \widehat{W}$, standard weight-only criteria such as the Frobenius norm $\|\Delta W\|_F$ measure parameter discrepancy without considering how the layer operates during inference \citep{hsu2022fisherweighted, wang2025svdllm}. For an input vector $x$ with second-moment matrix $\Sigma_x = \mathbb{E}[x x^\top]$, the expected squared perturbation of the linear output can be expressed in a data-weighted form \citep{wang2025svdllm, kalle2025distribution}:
\begin{equation}
\mathbb{E}\left[\|\Delta W x\|_2^2\right] = \operatorname{tr}\left(\Delta W \Sigma_x \Delta W^\top\right).
\label{eq:activation_weighted_residual}
\end{equation}
The Frobenius residual aligns with this output perturbation only in the isotropic case where $\Sigma_x = c I$, yielding $c \|\Delta W\|_F^2$. In practice, LLM activation distributions can be strongly anisotropic, with activation magnitudes varying substantially across channels \citep{dettmers2022llmint8, xiao2023smoothquant, sun2024massive}. Consequently, the same Frobenius error can lead to very different output perturbations depending on the alignment of discarded components with high-variance activation directions. Although truncated SVD and MPO impose distinct structural constraints, restricting matrix rank versus bounding internal tensor-network bonds, both standard formulations target unweighted weight-space error and remain blind to $\Sigma_x$ \citep{eckart1936approximation, oseledets2011tensortrain}.

\subsection{Layer-Wise Sensitivity as a Diagnostic}
\label{sec:background:diagnostic}

To examine how weight-space truncation behaves across network depth, we conducted preliminary layer-wise compression tests on Llama~3.2-1B-Instruct and Qwen3-1.7B. Functional degradation varied markedly across layers and projection groups. Across these configurations, the layer 2 MLP of Qwen3-1.7B exhibited extreme fragility, with projection-level compressions localizing the primary degradation on the down-projection matrix.

Standard weight-space diagnostics fail to identify this failure mode: the singular value spectrum, Frobenius reconstruction error, and parameter cosine similarity of this matrix do not differ substantially from those of corresponding matrices in other layers. In contrast, evaluating the reconstruction residual $\Delta W = W - \widehat{W}$ under empirical data distributions reveals a severe anomaly. Specifically, we evaluate the activation-weighted residual $E_{\mathrm{act}} = \mathbb{E}\left[\|\Delta W x\|_2^2\right]$ alongside a Fisher-weighted variant that incorporates output-loss sensitivity, following the Fisher-weighting principle~\citep{hsu2022fisherweighted}:
\begin{equation}
E_{\mathrm{Fisher}} = \sum_j f_{y,j} \left[\Delta W \Sigma_x \Delta W^\top\right]_{jj},
\label{eq:diagnostic_fisher}
\end{equation}
where $\Sigma_x = \mathbb{E}[xx^\top]$ is the empirical uncentered input-activation second-moment matrix, and $f_{y,j} = \mathbb{E}\left[(\partial \mathcal{L}_{\mathrm{CLM}} / \partial y_j)^2\right]$ denotes the empirical diagonal Fisher information regarding the $j$-th output feature dimension (channel) of the layer activation $y = Wx$. In this formulation, $\left[\Delta W \Sigma_x \Delta W^\top\right]_{jj}$ measures the expected squared reconstruction error in output channel $j$, making $E_{\mathrm{Fisher}}$ a second-order approximation of the expected loss degradation $\mathbb{E}[\Delta \mathcal{L}_{\mathrm{CLM}}]$ induced by truncation. We isolate this diagnostic on TSVD to examine parameter truncation directly, avoiding the structural confounders of mode tensorization.

As summarized in Table~\ref{tab:diagnostic_evidence}, the layer 2 down-projection is an extreme outlier under both data-aware metrics, producing an activation-weighted error over 900 times the cross-layer median and a Fisher-weighted error exceeding 37,000 times the median. This diagnostic demonstrates that unweighted weight truncation can discard components that align strongly with dominant activation channels and sensitive output directions, providing the primary motivation for activation-aware factorization.

\begin{table}[t]
\centering
\small
\begin{tabular}{lccc}
\toprule
Diagnostic & Layer 2 & Layer median & Ratio \\
\midrule
$E_{\mathrm{act}}$   & $5.218 \times 10^{5}$  & $5.741 \times 10^{2}$  & $908.9$ \\
$E_{\mathrm{Fisher}}$ & $2.440 \times 10^{-2}$ & $6.440 \times 10^{-7}$ & $37{,}890$ \\
\bottomrule
\end{tabular}
\caption{TSVD diagnostic metrics for Qwen3-1.7B down projection matrix.}
\label{tab:diagnostic_evidence}
\end{table}

\subsection{From Diagnostic Weighting to Activation-Aware Decomposition}
\label{sec:background:bridge}

While the diagnostics in Section~\ref{sec:background:diagnostic} evaluate a fixed approximation retrospectively, activation-aware compression intervenes before truncation to protect sensitive parameter directions. Optimizing the full bilinear forms in Eq.~\eqref{eq:activation_weighted_residual} or Eq.~\eqref{eq:diagnostic_fisher} during tensor decomposition can require dense transformations or specialized solvers, increasing computational cost \citep{kalle2025distribution, beatini2026awt}.

Instead, we adopt a tractable coordinate-wise approximation: rescaling input channels with an invertible diagonal transformation $D_x$ derived from empirical activation magnitudes \citep{yuan2023asvd, beatini2026awt}. Geometrically, $D_x$ expands high-magnitude channels, prioritizing their parameter directions during low-rank truncation. Similarly, our exploratory Fisher-like variant uses channel-wise weight gradients rather than full output sensitivities. By pairing SVD with ASVD and MPO with AMPO under strictly matched rank schedules, our evaluation directly tests whether simple diagonal channel preconditioning suffices to resolve localized catastrophic collapse.
\section{Activation-Aware Post-Training Decomposition}
\label{sec:method}

\subsection{Post-Training Factorization Setting}
\label{sec:method:setting}

Let $W \in \mathbb{R}^{d_{\mathrm{out}} \times d_{\mathrm{in}}}$ denote the parameter matrix of a trained linear projection. We seek a structured approximation $\widehat{W}$ that reduces the parameter budget without updating the remaining network weights. Throughout this work, derivations follow the standard column-vector convention ($y = W x$).

Weight-only factorizations construct $\widehat{W}$ directly from $W$. In contrast, activation-aware methods introduce an invertible diagonal scaling matrix $D_x \in \mathbb{R}^{d_{\mathrm{in}} \times d_{\mathrm{in}}}$ along the input coordinates, perform factorization and truncation within the scaled domain, and invert the scaling during inference. Before rank truncation, this preconditioning preserves the exact linear transformation, as $(W D_x) D_x^{-1} = W$ \citep{xiao2023smoothquant, lin2024awq, yuan2023asvd}.

\subsection{TSVD and ASVD}
\label{sec:method:asvd}

For the low-rank matrix baseline, let $W = U \Sigma V^\top$ denote the singular value decomposition. Retaining the top $r$ singular components yields
\begin{equation}
\widehat{W}_{\mathrm{SVD}} = U_r \Sigma_r V_r^\top = L_r R_r,
\label{eq:svd_factorization}
\end{equation}
with factors $L_r = U_r \Sigma_r^{1/2} \in \mathbb{R}^{d_{\mathrm{out}} \times r}$ and $R_r = \Sigma_r^{1/2} V_r^\top \in \mathbb{R}^{r \times d_{\mathrm{in}}}$. Excluding bias vectors, this truncated SVD baseline requires
\begin{equation}
P_{\mathrm{SVD}} = r(d_{\mathrm{in}} + d_{\mathrm{out}})
\label{eq:svd_parameter_count}
\end{equation}
parameters.

Activation-Aware SVD (ASVD) modifies the matrix presented to truncation using empirical calibration statistics \citep{yuan2023asvd}. For each input channel $i \in \{1, \ldots, d_{\mathrm{in}}\}$, we compute
\begin{equation}
a_i = \frac{1}{N}\sum_{n=1}^{N}|x_{n,i}|, \qquad s_i = (a_i + \varepsilon_x)^{\alpha},
\label{eq:activation_scale}
\end{equation}
where $N$ denotes the number of calibration tokens, and the parameters $\alpha = 0.5$ and $\varepsilon_x = 10^{-6}$ are chosen to provide numerical stability. Setting $D_x = \operatorname{diag}(s_1, \ldots, s_{d_{\mathrm{in}}})$, ASVD computes rank-$r$ truncation on the scaled matrix $W D_x$:
\begin{equation}
\widehat{W}_{\mathrm{ASVD}} = \operatorname{SVD}_r(W D_x) D_x^{-1}.
\label{eq:asvd}
\end{equation}
For a prescribed rank $r$, truncated SVD minimizes the Frobenius residual in the scaled coordinates \citep{eckart1936approximation}, which is equivalent to solving
\begin{equation}
\|(W - \widehat{W}) D_x\|_F^2 = \sum_{i=1}^{d_{\mathrm{in}}} s_i^2 \|\Delta W_{:,i}\|_2^2
\label{eq:asvd_weighted_geometry}
\end{equation}
over all rank-at-most-$r$ approximations. With $\alpha = 0.5$, parameter columns are weighted proportionally to empirical mean absolute activations ($s_i^2 \approx a_i$). In practice, the right factor $\operatorname{SVD}_r(W D_x)$ absorbs the inverted scaling matrix ($R_r \leftarrow R_r D_x^{-1}$), meaning ASVD requires no additional input scaling operation during inference and stores no auxiliary scale parameters.

\subsection{MPO Factorization}
\label{sec:method:mpo}

Matrix Product Operator (MPO) decomposition replaces a single global matrix rank with a structured chain of internal tensor-network ranks \citep{oseledets2011tensortrain, novikov2015tensorizing, gao2020mpo}. Given a weight matrix $W \in \mathbb{R}^{d_{\mathrm{out}} \times d_{\mathrm{in}}}$, we factorize the dimensions into $K$ constituent modes:
\begin{equation}
d_{\mathrm{out}} = \prod_{k=1}^{K} m_k, \qquad d_{\mathrm{in}} = \prod_{k=1}^{K} n_k,
\label{eq:mpo_mode_factorization}
\end{equation}
reshape $W$ into an order-$2K$ tensor, and interleave output and input modes in canonical order $(m_1, n_1, \ldots, m_K, n_K)$. The compressed operator is parameterized as a train of 4-tensors (cores):
\begin{equation}
G^{(k)} \in \mathbb{R}^{r_{k-1} \times m_k \times n_k \times r_k}, \qquad r_0 = r_K = 1,
\label{eq:mpo_cores}
\end{equation}
where $\mathbf{r} = (r_0, r_1, \ldots, r_K)$ denotes the bond rank vector. Contracting these cores across auxiliary bond indices yields the approximated linear map, requiring
\begin{equation}
P_{\mathrm{MPO}} = \sum_{k=1}^{K} r_{k-1} m_k n_k r_k
\label{eq:mpo_parameter_count}
\end{equation}
scalar parameters.

The core tensors are obtained via sequential TT-SVD truncations across successive tensor unfoldings \citep{oseledets2011tensortrain, gao2020mpo}. Because sequential TT-SVD decomposes the tensor one mode at a time, it produces a greedy, quasi-optimal approximation rather than a global minimum for a target rank $\mathbf{r}$ \citep{oseledets2011tensortrain}. In practice, the realized bond ranks are bounded both by our chosen rank cap and by the physical dimensions of the tensor modes (see~\ref{app:rank_schedules}).

\subsection{Activation-Aware Matrix Product Operator (AMPO)}
\label{sec:method:ampo}

Following the principle of activation-aware preconditioning \citep{yuan2023asvd}, Activation-Aware Matrix Product Operator (AMPO) incorporates the empirical channel-scaling matrix $D_x$ from Eq.~\eqref{eq:activation_scale} directly prior to tensorization. Let $\mathcal{T}_{\mathbf{r}}(\cdot)$ denote the linear operator reconstructed from sequential TT-SVD under fixed mode factorizations and internal rank schedule $\mathbf{r}$. AMPO factorizes the preconditioned parameter matrix $W D_x$ and inverts the transformation during evaluation:
\begin{equation}
\widehat{W}_{\mathrm{AMPO}} = \mathcal{T}_{\mathbf{r}}(W D_x) D_x^{-1}.
\label{eq:ampo}
\end{equation}
In controlled comparisons, MPO and AMPO share identical tensorizations and internal rank caps $\mathbf{r}$. Letting $\widehat{W}' = \mathcal{T}_{\mathbf{r}}(W D_x)$ denote the low-rank tensor approximation within the preconditioned coordinates, the truncation residual satisfies:
\begin{equation}
\|W D_x - \widehat{W}'\|_F = \|(W - \widehat{W}_{\mathrm{AMPO}}) D_x\|_F.
\label{eq:ampo_scaled_residual}
\end{equation}
Consequently, input channels with larger empirical activation magnitudes $s_i$ exert greater influence during sequential TT-SVD truncations.

Unlike our matrix SVD implementation, AMPO does not absorb the inverse scaling $D_x^{-1}$ into its internal core tensors. Instead, AMPO stores $D_x^{-1}$ as a separate scaling vector and applies it directly to the layer input during inference ($y = \widehat{W}' (D_x^{-1} x)$). This introduces an auxiliary parameter overhead of $d_{\mathrm{in}}$ scalars per projection, while remaining strictly post-training with zero gradient fine-tuning.

\subsection{Fisher-Like Extensions}
\label{sec:method:fisher}

Motivated by Fisher-weighted low-rank factorization \citep{hsu2022fisherweighted}, we evaluate a gradient-derived channel statistic as an alternative calibration signal. For calibration window $b \in \{1, \ldots, B\}$, let $\mathcal{L}_b$ denote the mean next-token cross-entropy loss, and let $W_{o,i}$ represent the weight connecting input channel $i$ to output channel $o$. We accumulate the empirical gradient energy across output channels:
\begin{equation}
f_i = \frac{1}{B}\sum_{b=1}^{B}\sum_{o=1}^{d_{\mathrm{out}}} \left(\frac{\partial\mathcal{L}_b}{\partial W_{o,i}}\right)^2,
\label{eq:fisher_like_statistic}
\end{equation}
and construct the diagonal preconditioner:
\begin{equation}
D_f = \operatorname{diag}\left(\sqrt{\max(f_1,\varepsilon_f)},\ldots, \sqrt{\max(f_{d_{\mathrm{in}}},\varepsilon_f)}\right),
\label{eq:fisher_diagonal}
\end{equation}
where $\varepsilon_f = 10^{-8}$ prevents numerical underflow. Because gradients of the window-mean loss are squared prior to accumulation, $f_i$ represents a Fisher-like channel sensitivity metric rather than an exact empirical Fisher information diagonal.

Substituting $D_f$ in place of $D_x$ in Eq.~\eqref{eq:asvd} and Eq.~\eqref{eq:ampo} defines Fisher-like SVD and Fisher-like MPO, respectively. Gradients serve strictly to compute the diagonal scales and do not perform post-truncation parameter optimization. Furthermore, $f_i$ operates along input channels to precondition parameter matrices, which distinguishes it from the diagnostic output weighting $f_{y,j}$ introduced in Eq.~\eqref{eq:diagnostic_fisher}.

\subsection{Matched Schedules and Cost Accounting}
\label{sec:method:accounting}

SVD, ASVD, and Fisher-like SVD share identical matrix ranks and factor parameter counts. Similarly, MPO, AMPO, and Fisher-like MPO share common mode factorizations and TT-rank schedules. However, the calibration-aware MPO variants store auxiliary input scaling vectors $D_x^{-1}$ (or $D_f^{-1}$), which introduces $d_{\mathrm{in}}$ additional scalar parameters per compressed projection. For an entire MLP block consisting of gate, up and down projection matrices, this accounts for an exact overhead of $2 d_{\mathrm{hidden}} + d_{\mathrm{MLP}}$ parameters (10,240 scalars in Qwen3-1.7B and 20,480 in Qwen3-8B), which are included in all reported parameter counts.

Because Eq.~\eqref{eq:svd_parameter_count} and Eq.~\eqref{eq:mpo_parameter_count} define fundamentally distinct discrete parameterizations, nominal compression percentages do not imply strictly identical parameter counts across factorization families. Across active compression levels, these boundary effects produce only minimal differences in realized parameter budgets (e.g., $50.0\%$ for SVD/ASVD versus $50.1\%$ for MPO/AMPO on Qwen3-8B MLPs; see~\ref{app:rank_schedules}). Consequently, while intra-family comparisons (SVD versus ASVD, and MPO versus AMPO under matched schedules) provide the strictest control, cross-family evaluations remain meaningful.
\section{Experimental Setup}
\label{sec:setup}

\subsection{Models and Intervention Design}
\label{sec:setup:sweep}

To assess the effect of calibration-aware preconditioning under matched parameter schedules, we conduct single-layer compression experiments on Qwen3-1.7B and Qwen3-8B \citep{yang2025qwen3}. Within the matrix decomposition family, we compare SVD, ASVD, and Fisher-like SVD (FWSVD); within the tensor decomposition family, we compare MPO, AMPO, and Fisher-like MPO (FWMPO).

Each intervention replaces a selected group of linear projections within a single transformer layer with their factorized counterparts, leaving all other projections and layers unchanged. The attention group comprises the query, key, value, and output projections, whereas the MLP group comprises the gate, up, and down projections. We evaluate both groups independently in the two models and additionally compress their union (attention + MLP, covering all seven projections) in Qwen3-1.7B; due to computational budget constraints, the combined intervention is omitted in Qwen3-8B (see Table~\ref{tab:model_profiles}). This sweep isolates layer-wise sensitivity; a separate multi-layer evaluation is described in Section~\ref{sec:setup:fullmodel}. Layer indices are zero-based throughout.

\begin{table}[tbp]
\centering
\caption{Models and intervention groups in the main sweep. Each intervention targets one layer in isolation.}
\label{tab:model_profiles}
\begin{tabular}{lcl}
\toprule
Model & Layers & Intervention groups \\
\midrule
Qwen3-1.7B & 28 & Attention, MLP, attention + MLP \\
Qwen3-8B & 36 & Attention, MLP \\
\bottomrule
\end{tabular}
\end{table}

The main sweep builds on our preliminary single-layer sensitivity analysis of Llama~3.2-1B-Instruct~\citep{meta2024llama32} and Qwen3-1.7B~\citep{yang2025qwen3} discussed in Section~\ref{sec:background}. Whereas that projection-level diagnostic isolated the down-projection matrix under weight-only TSVD as the primary source of fragility in the layer-2 MLP (see Table~\ref{tab:diagnostic_evidence}), the MLP interventions in the main sweep compress all three feed-forward projections jointly across both factorization families. Accordingly, Table~\ref{tab:diagnostic_evidence} serves as qualitative motivating evidence rather than a matched benchmark for the main sweep.

\subsection{Compression and Calibration}
\label{sec:setup:calibration}

For each method, layer, and intervention group, we evaluate eleven nominal compression levels from 0\% to 100\% in increments of 10 percentage points, yielding $10{,}296$ configurations in total. Nominal compression refers strictly to the targeted projection matrices rather than the complete model. As described in Section~\ref{sec:method:accounting}, comparisons within each decomposition family share identical precomputed rank schedules, and all MPO variants share a deterministic five-core tensorization. \ref{app:rank_schedules} details the projection shapes, mode factorizations, rank schedules, and realized representation sizes, including the auxiliary scale vectors stored by calibration-aware MPO variants.

The two boundary levels require separate interpretation. At 0\% nominal compression, each method constructs a maximum-feasible-rank factorization rather than reverting to a dense passthrough; this decomposed endpoint can be non-compressive or expansive. At 100\% nominal compression, the matrix rank or MPO internal rank cap is set to one rather than zero.

Calibration uses the first 128 consecutive, non-overlapping windows of 512 tokens (65,536 tokens in total) from the WikiText-2 training split \citep{merity2016pointer}, tokenized without added special tokens. ASVD and AMPO estimate the projection-specific input-channel statistics in Eq.~\eqref{eq:activation_scale} with $\alpha=0.5$, while FWSVD and FWMPO compute the gradient-derived statistics in Eq.~\eqref{eq:fisher_like_statistic}. For a given calibration-aware method and layer, calibration is performed once over the union of targeted projections and reused across intervention groups and compression levels without updating model weights or optimizing the resulting factors. We also record wall-clock calibration time per layer to compare the computational overhead of activation-based and gradient-based preconditioning.

\subsection{Evaluation Protocol}
\label{sec:setup:metrics}

Models are evaluated on the test splits of WikiText-2 \citep{merity2016pointer} and Penn Treebank \citep{marcus1993penn}. Both the uncompressed dense model and its compressed counterpart process identical tokenized sequences without added special tokens, using sliding windows of 8,192 tokens with a stride of 4,096 and discarding previously scored overlap. Model forward passes execute in BF16, whereas calibration statistics, SVD, and sequential TT-SVD are computed in FP32 working precision before casting factors and auxiliary scales back to the model's original data type, which can introduce minor rounding errors.

Functional preservation is measured via three complementary metrics: next-token perplexity (PPL), Kullback--Leibler divergence (KL) from the dense output distribution to the compressed distribution \citep{kullback1951information}, and linear centered kernel alignment (CKA) between their final-layer hidden states \citep{kornblith2019similarity}. KL is reported in bits. Lower PPL and KL values and higher CKA values indicate better language modeling, output-distribution agreement, and representational alignment, respectively.

KL and CKA are computed within each evaluation window on unshifted token positions and averaged across windows, whereas PPL is computed over shifted next-token targets. The dense model supplies the reference logits and hidden states for KL and CKA; normalized PPL metrics use the independent original-model PPL reference. The sweep evaluates language-modeling behavior and internal representational alignment rather than downstream task accuracy. Perplexity alone may fail to capture degradation in downstream capabilities \citep{jaiswal2024compressing}.

\subsection{Comparison Conventions}
\label{sec:setup:analysis}

Each calibration-aware method is paired with its weight-only baseline at identical model, layer, intervention group, compression level, and dataset. To quantify both relative improvement over the baseline and degradation with respect to the original model, we define
\begin{equation}
R_{a,b,\ell,c} =
\frac{\mathrm{PPL}_{a,\ell,c}}{\mathrm{PPL}_{b,\ell,c}},
\qquad
Q_{m,\ell,c} =
\frac{\mathrm{PPL}_{m,\ell,c}}{\mathrm{PPL}_{M,\mathrm{original}}}.
\label{eq:ppl_ratios}
\end{equation}
where $a$ and $b$ denote the calibration-aware method and its weight-only counterpart, respectively, $m$ denotes the compression method, $\ell$ the intervened layer, and $c$ the nominal compression percentage. The denominator $\mathrm{PPL}_{M,\mathrm{original}}$ corresponds to the uncompressed model $M$ evaluated on the same corpus. Thus, $R<1$ indicates lower perplexity for the calibration-aware method, whereas $Q_m>1$ indicates degradation in perplexity relative to the original model. The model, intervention group, and dataset indices are omitted from the numerator for clarity.

The original-model perplexities were obtained from independent dense evaluations using the same recorded evaluation settings. Although exact equivalence of the scored token windows cannot be established retrospectively for the single-layer sweep, these references provide a common normalization across methods, distinct from the decomposed 0\% compression endpoints.

Complementary changes in output-distribution fidelity and representational alignment are quantified through paired differences in KL divergence and CKA, defined as $\Delta\mathrm{KL} = \mathrm{KL}_a - \mathrm{KL}_b$ and $\Delta\mathrm{CKA} = \mathrm{CKA}_a - \mathrm{CKA}_b$. Negative $\Delta\mathrm{KL}$ and positive $\Delta\mathrm{CKA}$ favor the calibration-aware method.

Primary aggregate comparisons span 10--90\% nominal compression, pooling both corpora with equal weight per observation. This yields 1,512 paired observations per method comparison in Qwen3-1.7B when all three intervention groups are included, and 1,296 in Qwen3-8B. Cross-model comparisons are restricted to the common attention and MLP groups, yielding 1,008 and 1,296 paired observations, respectively. Aggregate PPL ratios are computed as the median of individual $R$ values rather than as the ratio of separately pooled perplexities.

To characterize functional sensitivity across network depth, we construct layer-wise sensitivity maps using median KL divergence with respect to the original model. Each cell aggregates 18 observations corresponding to nine compression levels and two corpora for a given method, layer, and intervention group. Local compression trajectories retain the individual corpus results and extend to 90\% nominal compression to examine more aggressive truncation regimes. Since each configuration has a single recorded evaluation, the reported aggregates are descriptive rather than estimates of variability across independent experimental repetitions.

\subsection{Simultaneous Multi-layer Compression}
\label{sec:setup:fullmodel}

To assess cumulative degradation, we additionally evaluate 16 compressed configurations: SVD, ASVD, MPO, and AMPO in each model at nominal global parameter-reduction targets of 10\% and 20\%. These targets refer to the total model parameter count, unlike the local percentages in the single-layer sweep. Layer-wise compression allocations are selected from the single-layer sweep results using mixed-integer linear programming (MILP). For each option, we calculate parameter savings and estimate a quality-loss cost based on increases in log-perplexity and KL divergence relative to the uncompressed model. The MILP minimizes the worst-case cumulative cost across WikiText-2 and Penn Treebank, plus a penalty for CKA loss ($1 - \text{CKA}$) weighted by $0.001$, while reaching the global parameter target without exceeding it by more than $0.05$ percentage points. Because this optimization relies on single-layer data, it does not account for interactions between simultaneously compressed layers. Unselected projections remain dense, and all transformer blocks remain active. Table~\ref{tab:global_budgets} gives the coverage and realized reduction, calculated as $100\times(1-\frac{N_{\mathrm{reported}}}{N_{\mathrm{native}}})$. Native parameter counts are $1{,}720{,}574{,}976$ for Qwen3-1.7B and $8{,}190{,}735{,}360$ for Qwen3-8B. These are reported parameter counts, not measurements of auxiliary-buffer storage, peak memory, or latency.

\begin{table}[tbp]
\centering
\small
\setlength{\tabcolsep}{4pt}
\caption{Coverage and reported parameter reduction of the multi-layer allocations. Each row specifies a shared allocation for the two methods in a family. A selected layer may have only its attention or MLP projections compressed; every block remains active. The complete layer, projection, and rank allocations accompany the raw results.}
\label{tab:global_budgets}
\begin{tabular}{lrrrr}
\toprule
Pair & Target (\%) & Layers & Projections & Reduction (\%) \\
\midrule
\multicolumn{5}{l}{Qwen3-1.7B} \\
SVD/ASVD & 10 & 9/28 & 39 & 10.014 \\
SVD/ASVD & 20 & 15/28 & 66 & 20.028 \\
MPO/AMPO & 10 & 6/28 & 27 & 10.011 \\
MPO/AMPO & 20 & 10/28 & 43 & 20.023 \\
\midrule
\multicolumn{5}{l}{Qwen3-8B} \\
SVD/ASVD & 10 & 13/36 & 56 & 10.006 \\
SVD/ASVD & 20 & 25/36 & 105 & 20.003 \\
MPO/AMPO & 10 & 7/36 & 22 & 10.009 \\
MPO/AMPO & 20 & 16/36 & 55 & 20.030 \\
\bottomrule
\end{tabular}
\end{table}

Within each SVD/ASVD or MPO/AMPO pair, the selected layers, projections, and rank specifications are identical. Allocations differ between families. The configurations record BF16 evaluation, 8,192-token windows with stride 4,096, and, for the aware methods, 128 calibration samples of length 512 using mean absolute input activations. PPL is compared with independently evaluated native controls for the same model and corpus, while KL and CKA use the recorded dense references.

The multi-layer AMPO comparison uses the corrected TT-SVD run series; the earlier implementation series is retained separately and is not treated as repeated-seed evidence. Recorded schedules and evaluation settings are matched within each family, but complete implementation-version identity is not established for every pair. We therefore treat the two experiment sets as complementary evidence. No Fisher-like multi-layer configurations or repeated-seed evaluations are available.

\section{Results}
\label{sec:results}

\subsection{Recovery of Sensitive Layers through Activation-Aware Decomposition}
\label{sec:results:layer2}

The layer-2 MLP of Qwen3-1.7B clearly illustrates the gap between weight-space approximation and functional preservation. Across all 28 MLP interventions, layer~2 exhibits the highest median normalized perplexity ($Q_m$) under both weight-only baselines over the 10--90\% nominal compression range. Consistent with the diagnostic in Section~\ref{sec:background}, severe degradation appears even at low compression.

\begin{figure}[!htbp]
\centering
\includegraphics[width=\linewidth,height=0.77\textheight,keepaspectratio]{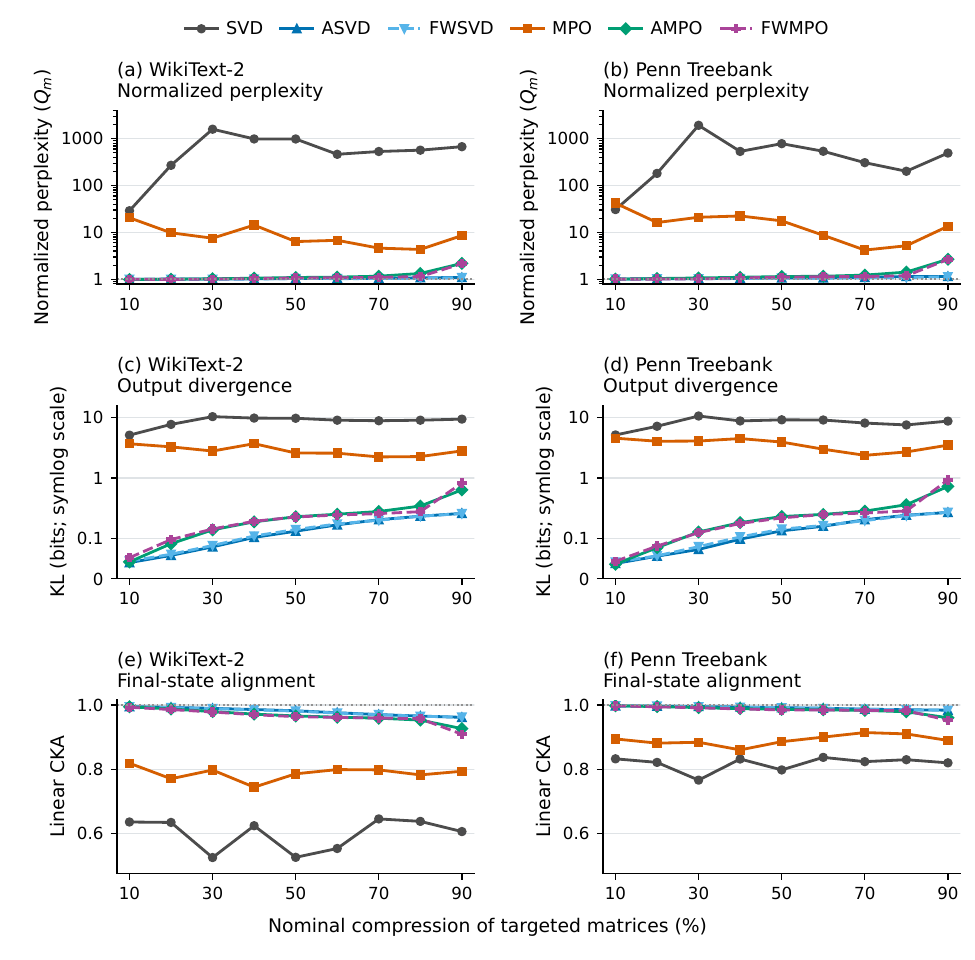}
\caption{Functional recovery of the Qwen3-1.7B layer-2 MLP under activation-aware factorization. Each intervention jointly compresses the gate, up, and down projections. The two corpora are shown separately over 10--90\% nominal compression. Perplexity is normalized to the independent original-model reference for the corresponding corpus (Section~\ref{sec:setup:analysis}); KL (bits) and linear CKA use the dense outputs and final hidden states recorded during evaluation. PPL is shown on a logarithmic scale, with the dotted line marking $Q_m=1$; KL uses a symmetric-log scale with a linear region below 0.1 bits.}
\label{fig:layer2_recovery}
\end{figure}

As shown in Figure~\ref{fig:layer2_recovery}, 10\% nominal compression on WikiText-2 raises PPL from 14.64 for the original model to 424.45 with SVD and 300.81 with MPO, alongside KL divergences of 5.13 and 3.69~bits and substantial shifts in the final hidden states. At the same compression level, ASVD and AMPO keep PPL at 14.63 and 14.54, respectively. This stability holds under more aggressive truncation: at 50\% compression, PPL reaches 14,399.63 with SVD and 93.39 with MPO, whereas ASVD and AMPO remain at 15.22 and 16.00.

Over both corpora and the entire 10--90\% range, the median $Q_m$ decreases from 532.61 to 1.04 with ASVD and from 9.254 to 1.11 with AMPO. Median KL divergence decreases from 8.97 to 0.13~bits and from 3.14 to 0.23~bits, respectively. FWSVD and FWMPO exhibit comparable recovery, attaining median $Q_m$ values of 1.036 and 1.076. The agreement between PPL, KL, and CKA in this intervention supports the interpretation that input-channel preconditioning preserves functionality that is lost under weight-only truncation, rather than merely improving one evaluation metric.

The recovery is nevertheless compression-dependent. At 90\% nominal compression, AMPO reaches $Q_m = 2.19$ on WikiText-2 and $2.67$ on PTB, while FWMPO reaches 2.15 and 2.65. Although both substantially outperform MPO at this level, the residual degradation indicates that recovery weakens at the highest evaluated compression. These results demonstrate substantial functional recovery of the sensitive MLP block through activation-aware decomposition. Although the preliminary TSVD ablations identified the down projection as the primary source of degradation, the joint compression of all three MLP projections in these experiments prevents us from attributing the observed recovery to any individual projection.

\subsection{Layer-wise Sensitivity and Generalization across Model Scales}
\label{sec:results:layers}

\begin{figure}[!htbp]
\centering
\includegraphics[width=\linewidth,height=0.77\textheight,keepaspectratio]{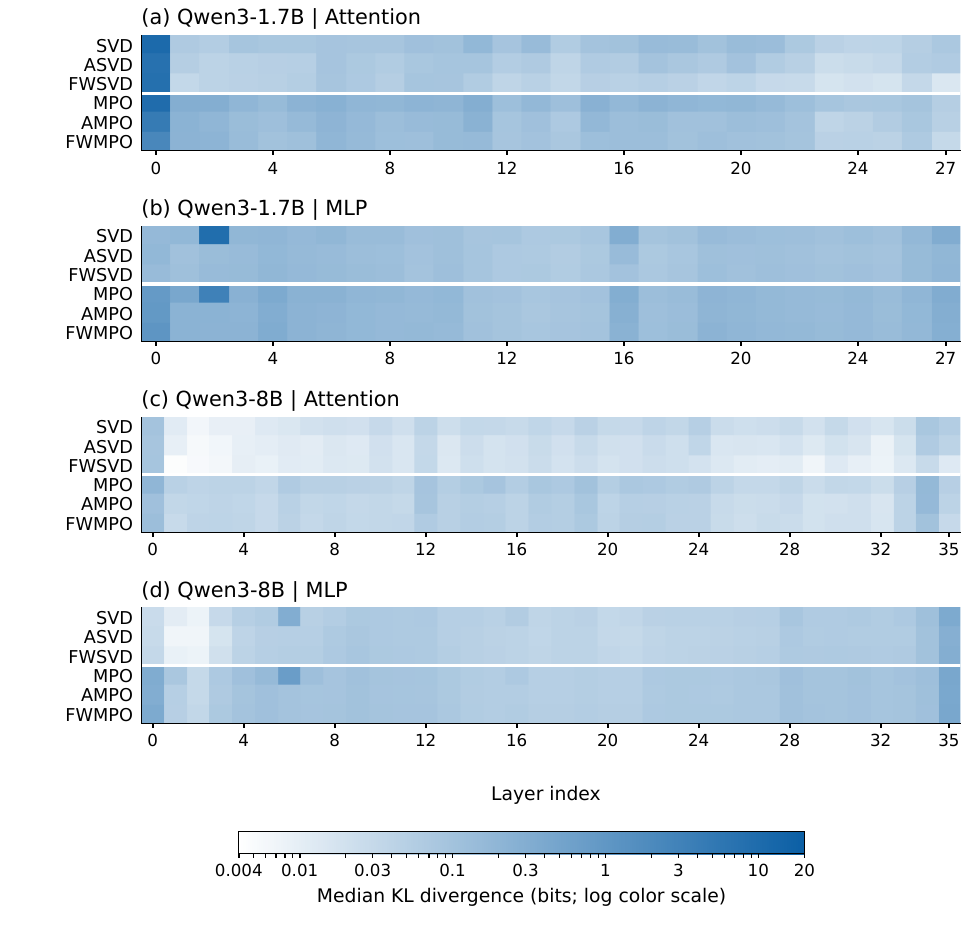}
\caption{Layer-wise sensitivity in Qwen3-1.7B and Qwen3-8B, measured by KL divergence from the original model's output distribution to that of the compressed model. Each cell is the median of 18 observations (nine nominal compression levels from 10\% to 90\% and two evaluation corpora) for a given method, layer, and intervention group. The panels share a logarithmic color scale in bits, with no clipping. Attention and MLP are the groups common to both models. The map summarizes typical output-distribution deviation rather than worst-case sensitivity or a parameter-matched ranking across decomposition families.}
\label{fig:methods_across_layers}
\end{figure}

The recovery of the layer-2 MLP raises the question of whether activation-aware decomposition mitigates sensitivity elsewhere in the network and at larger model scales. Figure~\ref{fig:methods_across_layers} summarizes median KL divergence across the nine active compression levels (10--90\%) and both corpora for the attention and MLP interventions common to Qwen3-1.7B and Qwen3-8B. Unlike original-model-normalized PPL ($Q_m$), KL divergence directly measures the deviation of the compressed output distribution from the dense reference. These maps show that functional sensitivity is concentrated in specific layers and projection groups rather than distributed uniformly across network depth.

In Qwen3-1.7B, activation-aware methods markedly reduce divergence in the layer-2 MLP, whereas the layer-0 attention projections remain sensitive. In the latter, median KL decreases from 10.781 to 7.219~bits with ASVD and from 9.59 to 4.39~bits with AMPO, while FWMPO reduces it further to 2.234~bits. Despite these reductions in divergence, median $Q_m$ remains elevated at 103.02 for ASVD, 11.36 for AMPO, and 3.07 for FWMPO. The combined full intervention is even more fragile: at 50\% nominal compression on WikiText-2, AMPO reaches $Q_m = 722.33$, compared with 4,471.99 for MPO and 85.81 for FWMPO. Thus, although input-channel preconditioning alleviates degradation in layer~0, it does not restore functionality across the full compression range; this residual sensitivity alone does not isolate an activation-independent failure mode.

Table~\ref{tab:sensitive_layer_recovery} summarizes the contrasting behavior of these two sensitive interventions. Both activation-aware and Fisher-like methods bring the median metrics close to their dense-model reference values in the layer-2 MLP, whereas substantial degradation remains in layer-0 attention even under the best-performing Fisher-like preconditioner.

\begin{table}[tbp]
\centering
\small
\setlength{\tabcolsep}{4pt}
\caption{Median normalized perplexity ($Q_m$), linear CKA,
and KL divergence for two sensitive interventions of
Qwen3-1.7B, pooling both corpora over the 10--90\%
nominal compression range. Bold values indicate the
best reported value for each metric within each intervention.}
\label{tab:sensitive_layer_recovery}
\begin{tabular}{lrrr}
\toprule
Method & $Q_m$ $\downarrow$ & CKA $\uparrow$ & KL (bits) $\downarrow$ \\
\midrule
\multicolumn{4}{l}{\textbf{Layer 0 -- Attention}} \\
SVD   & 781.012        & 0.2649          & 10.781 \\
ASVD  & 103.024        & 0.6992          & 7.219 \\
FWSVD & 126.246        & 0.6856          & 7.828 \\
\addlinespace[3pt]
MPO   & 526.220        & 0.4177          & 9.594 \\
AMPO  & 11.357         & 0.6781          & 4.391 \\
FWMPO & \textbf{3.070} & \textbf{0.8282} & \textbf{2.234} \\
\midrule
\multicolumn{4}{l}{\textbf{Layer 2 -- MLP}} \\
SVD   & 532.610        & 0.7056          & 8.969 \\
ASVD  & 1.044          & \textbf{0.9882} & \textbf{0.133} \\
FWSVD & \textbf{1.036} & 0.9879          & 0.142 \\
\addlinespace[3pt]
MPO   & 9.254          & 0.8394          & 3.141 \\
AMPO  & 1.109          & 0.9813          & 0.229 \\
FWMPO & 1.076          & 0.9827          & 0.223 \\

\bottomrule
\end{tabular}
\end{table}

Sensitivity is less pronounced in Qwen3-8B, yet remains heterogeneous across layers. In the layer-6 MLP, AMPO reduces median KL from 0.703 to 0.096~bits and lowers median $Q_m$ from 1.330 to 1.033. In contrast, the layer-35 MLP exhibits similar divergence across all tensor variants, with median $Q_m$ values of 1.368, 1.379, and 1.410 for MPO, AMPO, and FWMPO. Notably, although FWMPO improves CKA over MPO across all 18 matched observations in this intervention, it improves PPL in none of them. Hence, preserving final hidden-state geometry need not imply preserving next-token likelihood.

While the median KL maps summarize typical sensitivity, they can mask sharp degradation at higher compression levels. For example, in Qwen3-8B, the layer-0 MLP under ASVD exhibits a median KL of 0.028~bits, whereas its 90th percentile reaches 0.509~bits across the same 18 conditions. Accordingly, these maps should be read alongside the local compression trajectories rather than treated as worst-case bounds.

These results reflect matched rank schedules within each factorization family. Because nominal compression targets do not yield identical realized parameter counts across SVD and MPO, these comparisons should not be read as a parameter-matched ranking between decomposition families. The boundary configurations at 0\% and 100\% nominal compression are examined separately in~\ref{app:compression_endpoints}.

Table~\ref{tab:paired_method_effects} reports the paired aggregate results across the attention and MLP groups common to both models, complementing the layer-specific sensitivity analysis.

\begin{table}[tbp]
\centering
\small
\caption{Paired effects over the attention and MLP groups common to both models, at 10--90\% nominal local compression. The median is computed from individual paired PPL ratios \(R\) defined in Eq.~\ref{eq:ppl_ratios}, not from a ratio of pooled medians. Improvement fractions use strict inequalities for PPL, KL, and CKA; they are descriptive across configurations, not significance tests or repeated-seed estimates.}
\label{tab:paired_method_effects}
\begin{tabular}{lrrrr}
\toprule
 & & \multicolumn{3}{c}{Configurations improved (\%)} \\
\cmidrule(lr){3-5}
Comparison & Median $R$ & PPL & KL & CKA \\
\midrule
\multicolumn{5}{l}{Qwen3-1.7B ($N=1,008$ pairs per comparison)} \\
ASVD/SVD & 0.9869 & 69.3 & 91.4 & 90.4 \\
FWSVD/SVD & 0.9805 & 66.9 & 89.0 & 90.3 \\
AMPO/MPO & 0.9936 & 68.8 & 91.8 & 92.6 \\
FWMPO/MPO & 0.9917 & 66.9 & 84.1 & 88.1 \\
\midrule
\multicolumn{5}{l}{Qwen3-8B ($N=1,296$ pairs per comparison)} \\
ASVD/SVD & 0.9954 & 83.6 & 87.9 & 90.4 \\
FWSVD/SVD & 0.9941 & 84.6 & 79.2 & 87.1 \\
AMPO/MPO & 0.9979 & 78.7 & 90.4 & 90.1 \\
FWMPO/MPO & 0.9975 & 72.6 & 68.0 & 76.9 \\
\bottomrule
\end{tabular}
\end{table}

\subsection{Simultaneous Compression of Selected Layers}
\label{sec:results:fullmodel}

While the preceding experiments isolate single-layer interventions, they do not show whether activation-aware gains persist when multiple layers are compressed simultaneously. Table~\ref{tab:full_model_results} reports end-to-end performance for the multi-layer allocations defined in Section~\ref{sec:setup:fullmodel} at nominal global parameter-reduction targets of 10\% and 20\%. Within each factorization family, the weight-only baseline and its activation-aware counterpart share identical target projections and rank schedules.

ASVD and AMPO lower PPL relative to their weight-only baselines across all eight model--budget--corpus comparisons. At the 10\% global target on WikiText-2, ASVD achieves PPLs of 17.10 on Qwen3-1.7B and 8.76 on Qwen3-8B (versus 14.64 and 8.11 for the dense models), while AMPO reaches 19.67 and 9.49 under the corresponding tensor allocations. At the 20\% target, the benefit of calibration widens substantially: ASVD reduces PPL from 285.47 to 65.94 on Qwen3-1.7B and from 105.75 to 15.16 on Qwen3-8B, while AMPO lowers PPL from 52.50 to 47.57 on Qwen3-1.7B and from 54.65 to 37.10 on Qwen3-8B. Even with calibration, however, substantial degradation remains relative to the dense models at the 20\% compression target.

\begin{table*}[!t]
\centering
\small
\setlength{\tabcolsep}{4.2pt}
\caption{End-to-end metrics after simultaneous compression of selected layers.
The target is a nominal reduction relative to the total native parameter count;
realized reductions and allocation sizes are given in
Table~\ref{tab:global_budgets}.
Each row is one configuration evaluated on both corpora.
AMPO uses the corrected TT-SVD series.
Rows labeled by model name report the native controls, which are separate
from the historical 0\% decomposed endpoints.
Native KL residuals have magnitude below $3\times10^{-10}$ bits and are
displayed as approximately zero; all original values are retained in the raw data.
Arrows indicate the preferred direction of each metric.
Bold values denote the best result among compression methods for each
model, target, corpus, and metric.}
\label{tab:full_model_results}
\begin{tabular*}{\textwidth}{@{\extracolsep{\fill}}lrrrrrrr@{}}
\toprule
 & & \multicolumn{3}{c}{WikiText-2} & \multicolumn{3}{c}{Penn Treebank} \\
\cmidrule(lr){3-5}\cmidrule(lr){6-8}
Model / method & Target (\%)
& PPL $\downarrow$ & KL (bits) $\downarrow$ & CKA $\uparrow$
& PPL $\downarrow$ & KL (bits) $\downarrow$ & CKA $\uparrow$ \\
\midrule
\textbf{Qwen3-1.7B} & 0
& 14.64 & $\approx 0$ & 1.0000
& 24.34 & $\approx 0$ & 1.0000 \\
\addlinespace[3pt]
SVD & 10
& 20.67 & 1.1835 & 0.8455
& 39.04 & 1.3302 & 0.6817 \\
ASVD & 10
& \textbf{17.10} & \textbf{0.7763} & \textbf{0.9017}
& \textbf{29.25} & \textbf{0.7631} & 0.8757 \\
MPO & 10
& 21.15 & 1.0053 & 0.8914
& 35.75 & 1.0879 & \textbf{0.9307} \\
AMPO & 10
& 19.67 & 0.9050 & 0.8948
& 32.09 & 0.9339 & 0.9303 \\
\addlinespace[3pt]
SVD & 20
& 285.47 & 5.1886 & 0.5502
& 319.57 & 4.6091 & 0.5446 \\
ASVD & 20
& 65.94 & 2.9990 & 0.6782
& 139.92 & 3.2517 & 0.7291 \\
MPO & 20
& 52.50 & 2.6894 & \textbf{0.7773}
& 86.64 & 2.6423 & 0.8408 \\
AMPO & 20
& \textbf{47.57} & \textbf{2.5368} & 0.7706
& \textbf{78.24} & \textbf{2.5078} & \textbf{0.8475} \\
\midrule
\textbf{Qwen3-8B} & 0
& 8.11 & $\approx 0$ & 1.0000
& 13.14 & $\approx 0$ & 1.0000 \\
\addlinespace[3pt]
SVD & 10
& 11.09 & 0.6898 & 0.8483
& 18.11 & 0.6913 & 0.9461 \\
ASVD & 10
& \textbf{8.76} & \textbf{0.2943} & \textbf{0.9224}
& \textbf{14.38} & \textbf{0.2901} & \textbf{0.9658} \\
MPO & 10
& 9.55 & 0.4630 & 0.8864
& 15.89 & 0.4654 & 0.9552 \\
AMPO & 10
& 9.49 & 0.4581 & 0.8831
& 15.87 & 0.4674 & 0.9558 \\
\addlinespace[3pt]
SVD & 20
& 105.75 & 4.2256 & 0.5514
& 168.46 & 4.1754 & 0.7434 \\
ASVD & 20
& \textbf{15.16} & \textbf{1.2680} & \textbf{0.7770}
& \textbf{26.64} & \textbf{1.3451} & \textbf{0.8870} \\
MPO & 20
& 54.65 & 3.2043 & 0.5840
& 93.40 & 3.2730 & 0.6903 \\
AMPO & 20
& 37.10 & 2.6152 & 0.5952
& 65.97 & 2.7574 & 0.7429 \\
\bottomrule
\end{tabular*}
\end{table*}

Distributional and representational metrics offer a more nuanced view of these gains. ASVD improves KL and CKA in all eight paired comparisons, whereas AMPO improves KL in seven and CKA in five. Consequently, lower PPL does not imply uniform preservation across all three metrics. Moreover, because layer-wise budget allocations differ between the matrix and tensor families, end-to-end differences between ASVD and AMPO cannot be attributed solely to the decomposition format. Overall, these results support activation-aware preconditioning for the evaluated multi-layer allocations, while establishing a general compression policy would require independently optimized allocations and broader robustness evaluations.
\FloatBarrier
\section{Conclusion}
\label{sec:conclusion}

In this work, we introduce AMPO, an activation-aware variant of Matrix Product Operator (MPO) decomposition for post-training compression of large language models, together with a Fisher-like extension (FWMPO) that incorporates gradient-derived channel sensitivity. By rescaling input channels using empirical activation statistics or gradient-derived importance scores prior to sequential TT-SVD truncation, these methods incorporate functional information into the factorization process rather than minimizing unweighted reconstruction error in weight space, without requiring fine-tuning or retraining.

Our empirical analysis identifies two distinct forms of layer-wise compression sensitivity. The first is consistent with the effect of ignoring anisotropic input activation distributions during truncation. This behavior is most evident in the layer-2 MLP of Qwen3-1.7B, where both ASVD and AMPO prevent catastrophic collapse and largely restore dense performance. The second form persists even under activation-based or Fisher-like preconditioning, as observed in the first transformer layer (layer~0). Although activation-aware methods partially mitigate this degradation, its underlying cause remains open, indicating that layer-wise fragility is not governed solely by the channel-wise activation and gradient statistics considered here.

Across broader network regimes in Qwen3-1.7B and Qwen3-8B, activation-aware decomposition often improves functional preservation over weight-only baselines, though the magnitude of the gain varies across layers, projection groups, and compression levels. These benefits also carry over to simultaneous multi-layer compression, where ASVD and AMPO achieve lower perplexity than their weight-only counterparts at global parameter-reduction targets of 10\% and 20\%, even though substantial degradation remains at the 20\% target.

Taken together, these results suggest that effective post-training factorization may benefit from pairing functional preconditioning with sensitivity-aware rank allocation across transformer layers \citep{wang2025svdllmv2, abbasi2026zerosum}. Future work should investigate the mechanisms driving residual early-layer fragility and develop adaptive compression strategies that address both failure modes. Extending the evaluation across diverse model architectures, downstream tasks, and runtime inference metrics will further establish the practical scope of these methods.
\section{Acknowledgments}
\label{chap:acknowledgments}

\section*{Funding}

This research has been funded by ICECyL (Junta de Castilla y León) under project CCTT5/23/BU/0002 (QUANTUMCRIP); by the Horizon Europe project ELLIOT (GA No. 101214398); by project PID2025-176129NB-I00, funded by MICIU/AEI/10.13039/501100011033; and by the Universitat Rovira i Virgili under projects 2025INTER-03 (ComSCIAM) and 2023PFR-URV-00633.

\section*{SCAYLE}

This research has made use of the high-performance computing resources of the Castilla y León Supercomputing Center (SCAYLE, \url{https://www.scayle.es}), financed by the European Regional Development Fund (ERDF).

\section*{Code Availability}

The source code developed for this paper will be available upon reasonable request.

\section*{Declaration of generative AI and AI-assisted technologies in the manuscript preparation process}

During the preparation of this work, the authors used Gemini and ChatGPT to assist with code development and debugging, as well as to improve the readability, clarity, and language of the manuscript. After using these tools, the authors reviewed, verified, and edited the code and text as needed, and take full responsibility for the content of the published article.

\FloatBarrier

\onecolumn
\appendix
\raggedbottom

\makeatletter
\newenvironment{appendixtable}{\par\noindent\begin{minipage}{\linewidth}\def\@captype{table}\centering}{\end{minipage}\par\addvspace{2pt}}
\newenvironment{appendixfigure}{\par\addvspace{4pt}\noindent\begin{minipage}{\linewidth}\def\@captype{figure}\centering}{\end{minipage}\par\addvspace{4pt}}
\makeatother
\section{Shapes, Rank Schedules, and Realized Costs}
\label{app:rank_schedules}

\subsection{Projection shapes and tensorization}
\setlength{\abovecaptionskip}{4pt}
\setlength{\belowcaptionskip}{2pt}

Table~\ref{tab:projection_shapes} specifies the projection shapes in the PyTorch output-by-input convention; each output and input dimension determines its respective mode tuple in Table~\ref{tab:mpo_modes}, fixing the tensorization.

\noindent\begin{minipage}[t]{0.485\textwidth}
\vspace{0pt}
\begin{appendixtable}
\centering
\caption{Projection shapes, written as output dimension $\times$ input dimension.}
\label{tab:projection_shapes}
\small
\begin{tabular}{lll}
\toprule
Projections & Qwen3-1.7B & Qwen3-8B \\
\midrule
\texttt{q\_proj}, \texttt{o\_proj} & $2048\times2048$ & $4096\times4096$ \\
\texttt{k\_proj}, \texttt{v\_proj} & $1024\times2048$ & $1024\times4096$ \\
\texttt{gate\_proj}, \texttt{up\_proj} & $6144\times2048$ & $12288\times4096$ \\
\texttt{down\_proj} & $2048\times6144$ & $4096\times12288$ \\
\bottomrule
\end{tabular}
\end{appendixtable}
\end{minipage}\hfill
\begin{minipage}[t]{0.485\textwidth}
\vspace{0pt}
\begin{appendixtable}
\centering
\caption{Five-core mode factorizations used by MPO, AMPO, and FWMPO.}
\label{tab:mpo_modes}
\small
\begin{tabular}{rl}
\toprule
Dimension & Mode tuple \\
\midrule
1,024 & $(4,4,4,4,4)$ \\
2,048 & $(4,4,8,4,4)$ \\
4,096 & $(4,4,16,4,4)$ \\
6,144 & $(4,4,12,8,4)$ \\
12,288 & $(4,8,12,8,4)$ \\
\bottomrule
\end{tabular}
\end{appendixtable}
\end{minipage}\par

\subsection{Rank schedules}

Tables~\ref{tab:schedules17} and \ref{tab:schedules8} list all precomputed matrix ranks and MPO maximum internal-rank caps for the three projection classes: query/output (Q/O), key/value (K/V), and the three MLP projections. These schedules are shared within each factorization family.

For a maximum MPO cap $c$, the implemented recurrence is
\begingroup
\setlength{\abovedisplayskip}{4pt}
\setlength{\belowdisplayskip}{4pt}
\begin{equation}
 r_0=r_K=1,\qquad
 r_k=\min\!\left(c,r_{k-1}m_kn_k,\prod_{j=k+1}^{K}m_jn_j\right)
 \label{eq:rank_recurrence}
\end{equation}
\endgroup
for $k=1,\ldots,K-1$. A requested cap therefore need not be attained at every bond.

\noindent\begin{minipage}[t]{0.485\textwidth}
\vspace{0pt}
\begin{appendixtable}
\centering
\caption{Qwen3-1.7B schedules. Compression is nominal; \emph{max} denotes the largest feasible factorization.}
\label{tab:schedules17}
\small
\begin{tabular}{rrrrrrr}
\toprule
& \multicolumn{3}{c}{SVD rank} & \multicolumn{3}{c}{MPO rank cap} \\
\cmidrule(lr){2-4}\cmidrule(lr){5-7}
Compression & Q/O & K/V & MLP & Q/O & K/V & MLP \\
\midrule
0\% & max & max & max & max & max & max \\
10\% & 922 & 615 & 1383 & 239 & 235 & 449 \\
20\% & 820 & 546 & 1230 & 225 & 221 & 399 \\
30\% & 717 & 478 & 1076 & 211 & 206 & 349 \\
40\% & 615 & 409 & 922 & 194 & 191 & 298 \\
50\% & 513 & 341 & 769 & 177 & 173 & 252 \\
60\% & 410 & 273 & 615 & 158 & 154 & 225 \\
70\% & 308 & 204 & 462 & 136 & 133 & 195 \\
80\% & 205 & 136 & 308 & 111 & 107 & 158 \\
90\% & 103 & 68 & 154 & 77 & 73 & 111 \\
100\% & 1 & 1 & 1 & 1 & 1 & 1 \\
\bottomrule
\end{tabular}
\end{appendixtable}
\end{minipage}\hfill
\begin{minipage}[t]{0.485\textwidth}
\vspace{0pt}
\begin{appendixtable}
\centering
\caption{Qwen3-8B schedules. Compression is nominal; \emph{max} denotes the largest feasible factorization.}
\label{tab:schedules8}
\small
\begin{tabular}{rrrrrrr}
\toprule
& \multicolumn{3}{c}{SVD rank} & \multicolumn{3}{c}{MPO rank cap} \\
\cmidrule(lr){2-4}\cmidrule(lr){5-7}
Compression & Q/O & K/V & MLP & Q/O & K/V & MLP \\
\midrule
0\% & max & max & max & max & max & max \\
10\% & 1843 & 737 & 2765 & 242 & 239 & 483 \\
20\% & 1638 & 655 & 2458 & 228 & 225 & 455 \\
30\% & 1434 & 573 & 2150 & 213 & 210 & 426 \\
40\% & 1229 & 492 & 1843 & 197 & 194 & 394 \\
50\% & 1024 & 410 & 1536 & 180 & 177 & 359 \\
60\% & 819 & 328 & 1229 & 161 & 158 & 321 \\
70\% & 614 & 246 & 922 & 139 & 136 & 278 \\
80\% & 410 & 164 & 614 & 113 & 111 & 226 \\
90\% & 205 & 82 & 307 & 80 & 77 & 159 \\
100\% & 1 & 1 & 1 & 1 & 1 & 1 \\
\bottomrule
\end{tabular}
\end{appendixtable}
\end{minipage}\par

\subsection{Realized representation sizes}

Table~\ref{tab:realized_costs} reports the stored MLP representations for representative levels, including the decomposed endpoint. Counts are obtained from the archived parameter totals after subtracting the unchanged part of the model and are checked against Eqs.~\eqref{eq:svd_parameter_count}, \eqref{eq:mpo_parameter_count}, and \eqref{eq:rank_recurrence}. AMPO adds $2d_{\mathrm{hidden}}+d_{\mathrm{MLP}}$ stored scale elements: 10,240 in 1.7B and 20,480 in 8B. Fisher-like SVD and Fisher-like MPO have the same representation counts as ASVD and AMPO, respectively. These counts describe storage, not measured runtime or peak memory.

\begin{appendixtable}
\caption{Realized MLP representation sizes in millions of stored scalar parameters (rounded to three decimals). The dense MLP contains 37.749M parameters in 1.7B and 150.995M in 8B. The 0\% rows are historical decomposed endpoints, not dense passthroughs.}
\label{tab:realized_costs}
\small
\begin{tabular*}{\linewidth}{@{\extracolsep{\fill}}lrrrrrr@{}}
\toprule
 & \multicolumn{3}{c}{Qwen3-1.7B} & \multicolumn{3}{c}{Qwen3-8B} \\
\cmidrule(lr){2-4}\cmidrule(lr){5-7}
Nominal & SVD/ASVD & MPO & AMPO & SVD/ASVD & MPO & AMPO \\
\midrule
0\% & 50.332 & 38.733 & 38.744 & 201.327 & 152.569 & 152.590 \\
10\% & 33.989 & 33.992 & 34.002 & 135.905 & 135.860 & 135.880 \\
50\% & 18.899 & 18.871 & 18.882 & 75.497 & 75.340 & 75.360 \\
80\% & 7.569 & 7.555 & 7.565 & 30.179 & 30.116 & 30.136 \\
\bottomrule
\end{tabular*}
\end{appendixtable}

\clearpage
\section{Boundary Compression Configurations}
\label{app:compression_endpoints}

The nominal 0\% and 100\% configurations delimit the historical sweep but have different meanings from an untouched model and a removed projection.

\noindent\begin{minipage}[t]{0.485\textwidth}
\vspace{0pt}
\subsection{Maximum-feasible-rank endpoints (0\%)}

Figure~\ref{fig:zero_endpoints} reports the maximum-feasible-rank factorizations at 0\%. Their PPL values are close to the separately evaluated native controls, yet the factorizations can increase the stored representation size (Table~\ref{tab:realized_costs}) and are not dense passthroughs. Exact token-window identity between the historical sweep and the later native controls is not established by the archived metadata. Accordingly, the PPL comparison is descriptive; small differences do not establish improvements over a matched dense model. KL and CKA retain the dense-reference measurements from the original evaluations.

\end{minipage}\hfill
\begin{minipage}[t]{0.485\textwidth}
\vspace{0pt}
\subsection{Rank-one endpoints (100\%)}

At 100\% nominal compression, each targeted projection retains matrix rank one or an MPO internal rank cap of one. The projections and their transformer block remain active. Figure~\ref{fig:hundred_endpoints} shows the resulting heterogeneous degradation across methods, layers, and intervention groups, normalized to the independent original-model PPL reference for each corpus. Each cell reports the median of the two corpus-specific ratios, not an estimate of run-to-run uncertainty. Attention--MLP interventions were measured only in Qwen3-1.7B. These boundary configurations are distinct from the separate block-skipping ablations and should not be interpreted as deleting a layer or reducing the model to zero parameters.

\end{minipage}\par

\noindent\begin{minipage}[t]{0.485\textwidth}
\vspace{0pt}
\begin{appendixfigure}
\centering
\includegraphics[width=\linewidth,height=0.77\textheight,keepaspectratio]{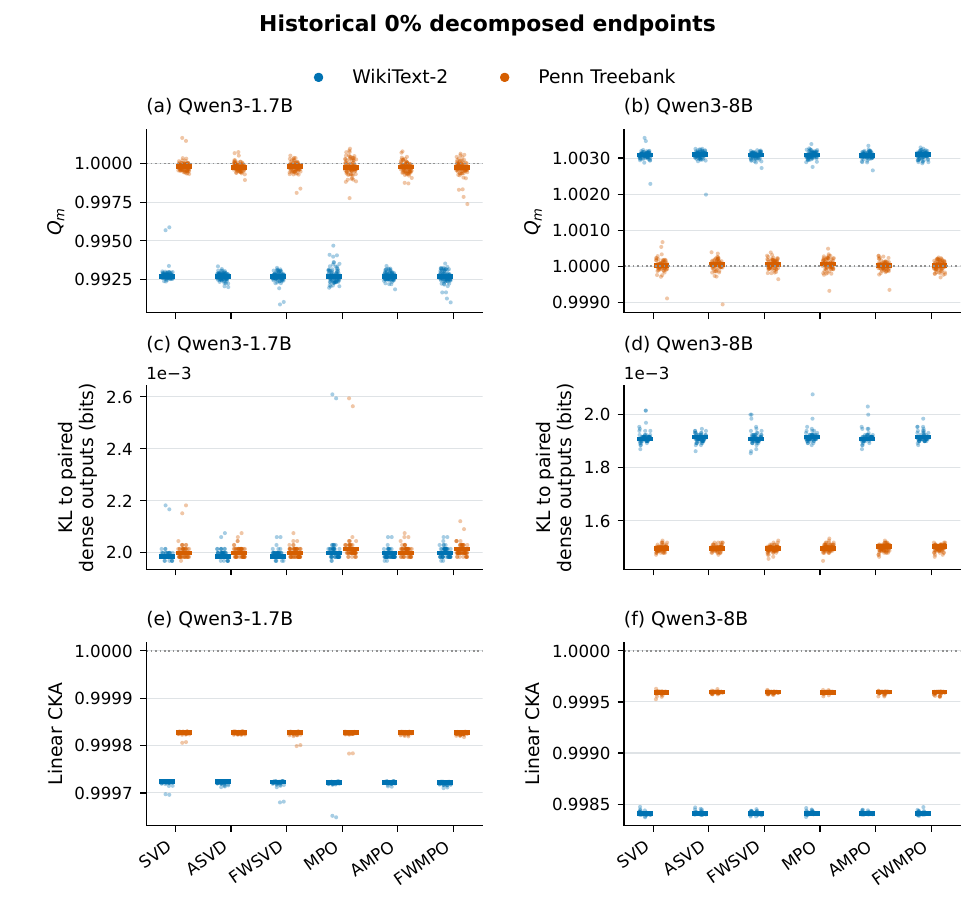}
\caption{Historical 0\% nominal endpoints. Columns correspond to the two models and rows to PPL difference, KL, and CKA. The maximum-feasible-rank decompositions are not dense passthroughs and can increase the parameter count. Dots show individual layer--group records, with corpus-specific median bars; they do not represent repeated seeds or confidence intervals. PPL differences use the independently supplied native controls as a descriptive cross-run comparison. Exact token-window identity between those controls and the historical sweep cannot be certified from the archived metadata. KL and final-hidden-state CKA retain their original dense-reference measurements. PPL, reference PPL, total parameter counts, and the calculated expansion are provided for every configuration in the accompanying CSV. Small cross-run PPL differences should not be interpreted as causal improvements.}
\label{fig:zero_endpoints}
\end{appendixfigure}
\end{minipage}\hfill
\begin{minipage}[t]{0.485\textwidth}
\vspace{0pt}
\begin{appendixfigure}
\centering
\includegraphics[width=\linewidth,height=0.77\textheight,keepaspectratio]{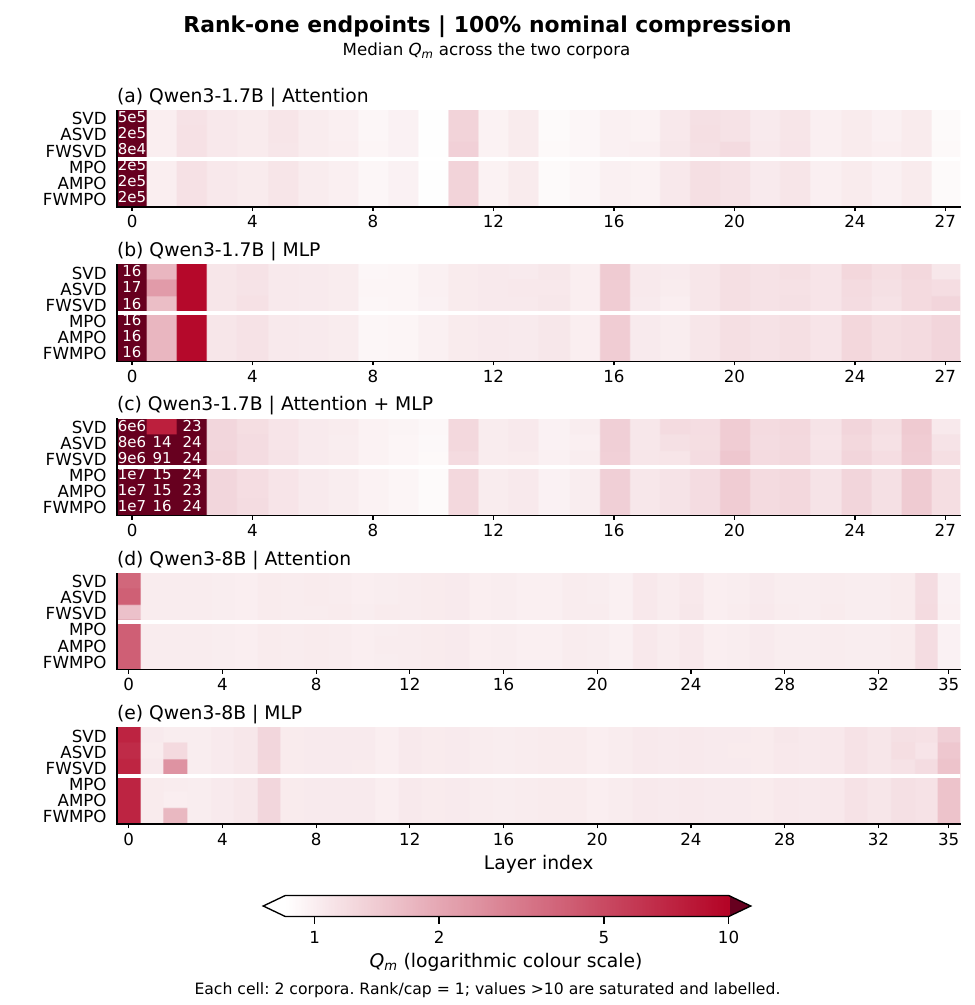}
\caption{Rank-one boundary configurations at 100\% nominal compression. The five panels show the measured model--group combinations; the combined attention+MLP intervention was measured only in Qwen3-1.7B. Each targeted matrix has rank one or an MPO internal rank cap of one; the projections and transformer block remain active, and total model parameters remain nonzero. Each cell is the median of the two corpus-specific perplexity ratios, normalized to the independent original-model PPL reference for the corresponding corpus. Both corpus-specific values are preserved separately in the CSV. The logarithmic color scale spans 0.85--10, with larger values saturated and annotated. This boundary experiment differs from skipping a block; available skip-layer measurements are stored as a distinct dataset.}
\label{fig:hundred_endpoints}
\end{appendixfigure}
\end{minipage}\par

\FloatBarrier
\twocolumn

\bibliographystyle{elsarticle-harv}
\bibliography{references}

\end{document}